\documentclass[letterpaper]{article}
\usepackage{aaai2027}
\usepackage[hyphens]{url}
\usepackage{graphicx}
\usepackage{natbib}
\usepackage{caption}

\usepackage{amsmath}
\usepackage{amssymb}
\usepackage{amsfonts}
\usepackage{booktabs}
\usepackage{multirow}
\newcommand{\venue}[1]{$_{\text{#1}}$}
\nocopyright

\title{SMCF: Brain-Inspired Spiking Multi-Compartment Fusion for Multimodal Sentiment Analysis}
\author{
    JinHe Lai, Huamin Wang, Hangchi Shen, Wangyong
}
\affiliations{
    Southwest University, Chongqing, China\\
    swuljk@email.swu.edu.cn
}

\begin{document}

\maketitle

\begin{abstract}
Multimodal Sentiment Analysis (MSA) demands sensitive discernment of subtle emotional expressions across linguistic, acoustic, and visual cues. While dense Artificial Neural Networks (ANNs) dominate MSA benchmarks, their steep computational overhead impedes deployment on energy-constrained edge devices. Spiking Neural Networks (SNNs) offer an event-driven paradigm, yet their affective computing applications remain largely confined to coarse discrete emotion classification. Porting SNNs to sentence-level continuous MSA regression exposes a severe bottleneck: Quantization-Amplified Modality Collapse. Under conventional single-path spiking fusion, dominant lexical representations rapidly saturate shared membrane potentials, quenching subtle acoustic and visual affective cues beneath discontinuous firing thresholds. To address this, we propose SMCF, a brain-inspired Spiking Multi-Compartment Fusion architecture within a hybrid spiking-dense framework. Drawing inductive bias from neocortical pyramidal neurons, SMCF physically routes linguistic, acoustic, and visual streams into segregated apical, basal, and somatic compartments for independent sub-threshold dendritic integration prior to joint somatic spike generation. We pair compartmental fusion with Temporal-Aware Alignment (TA-Align) to synchronize heterogeneous sequences onto unified spike steps and a lightweight continuous GRU state to mitigate temporal attenuation. Experiments on CMU-MOSI, CMU-MOSEI, and CH-SIMS show that SMCF achieves state-of-the-art fine-grained classification accuracy (50.45\% Acc-7 on CMU-MOSI and 49.55\% Acc-5 on CH-SIMS, with 5-seed averages of $49.48\pm0.88\%$ and $47.48\pm1.07\%$) alongside competitive continuous regression performance, while requiring only 0.39 mJ in prediction-backend theoretical compute energy (1.15 mJ including memory access).
\end{abstract}

\section{Introduction}

Multimodal Sentiment Analysis (MSA) aims to infer continuous sentiment intensity from heterogeneous temporal streams encompassing text, speech, and visual gestures, supporting applications in affective computing, opinion mining, and human--computer interaction~\cite{hazarika2020misa,tfn,tsai2019multimodal}. Modern MSA architectures predominantly leverage dense Artificial Neural Networks (ANNs)---including tensor outer products~\cite{tfn}, cross-modal attention~\cite{tsai2019multimodal}, subspace decomposition~\cite{yu2021learning,hazarika2020misa,wang2025dlf}, and state-space models~\cite{he2025msamba}---to capture intricate cross-modal dependencies. However, their strong predictive accuracy comes at the expense of substantial computational overhead and energy consumption, which severely restricts real-time affective deployment on resource-constrained edge and wearable devices.

\begin{figure}[t]
\centering
\includegraphics[width=1\linewidth]{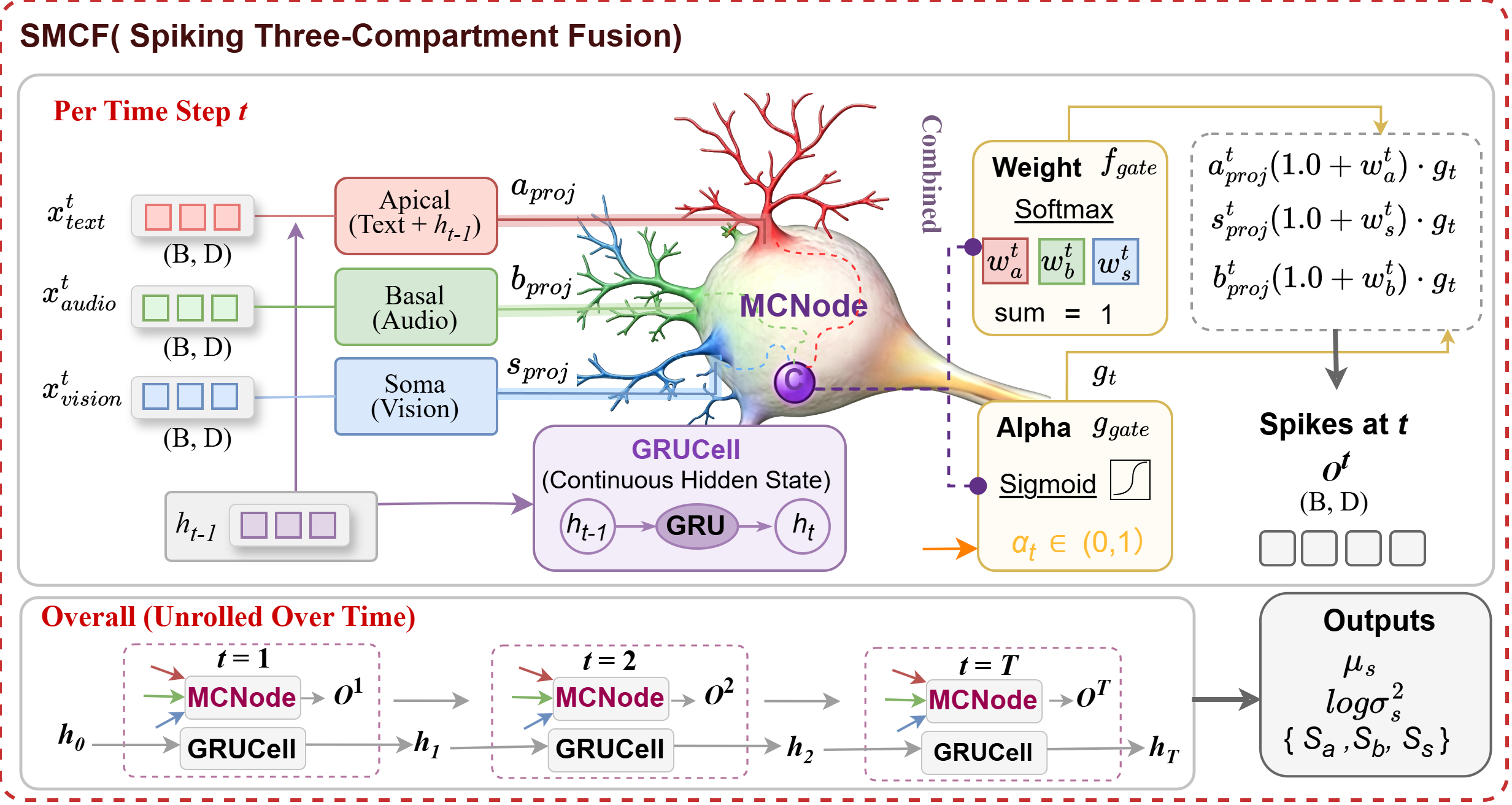}
\caption{\textbf{The Spiking Multi-Compartment Fusion (SMCF) module.} Linguistic, acoustic, and visual streams are routed into segregated apical, basal, and somatic compartments, enabling modality-specific sub-threshold dynamics, independent normalization, and a continuous GRU recurrent state that bypasses binary spike quantization.}
\label{fig:trimodal-mcrnn}
\end{figure}

Spiking Neural Networks (SNNs) have emerged as an intrinsically energy-efficient alternative owing to sparse, event-driven spike communication~\cite{wu2018stbp,fang2021sew,zhou2023spikformer,yao2023spikedriven,yao2025scaling}. While recent spiking affective models have shown promise in discrete Emotion Recognition in Conversation (ERC) and bimodal classification~\cite{SMILE,wang2025big,shen2025spiking}, adapting SNNs to sentence-level continuous MSA benchmarks (such as CMU-MOSI, CMU-MOSEI, and CH-SIMS) remains unexplored. Crucially, we uncover that porting SNNs to continuous sentiment regression cannot be achieved by merely replacing ANN operators with spiking counterparts. Instead, it triggers a fundamental failure mode absent in analog networks: \emph{Quantization-Amplified Modality Collapse}. In conventional single-path fusion (\emph{confluence-style fusion}), heterogeneous modalities are projected and summed into a shared membrane potential. Because pre-trained lexical embeddings (e.g., BERT features) exhibit substantially higher signal-to-noise ratios and activation magnitudes than raw acoustic or facial descriptors, text-driven currents rapidly charge the shared membrane beyond threshold. Consequently, subtle yet critical paralinguistic cues---such as a trembling voice or forced smile contradicting literal words (e.g., ``\emph{I'm fine}'')---are clipped beneath the discontinuous Heaviside firing threshold. Furthermore, iterative binary spike discretization over time attenuates long-range contextual memory required for fine-grained regression.

\begin{figure*}[t]
\centering
\includegraphics[width=\textwidth]{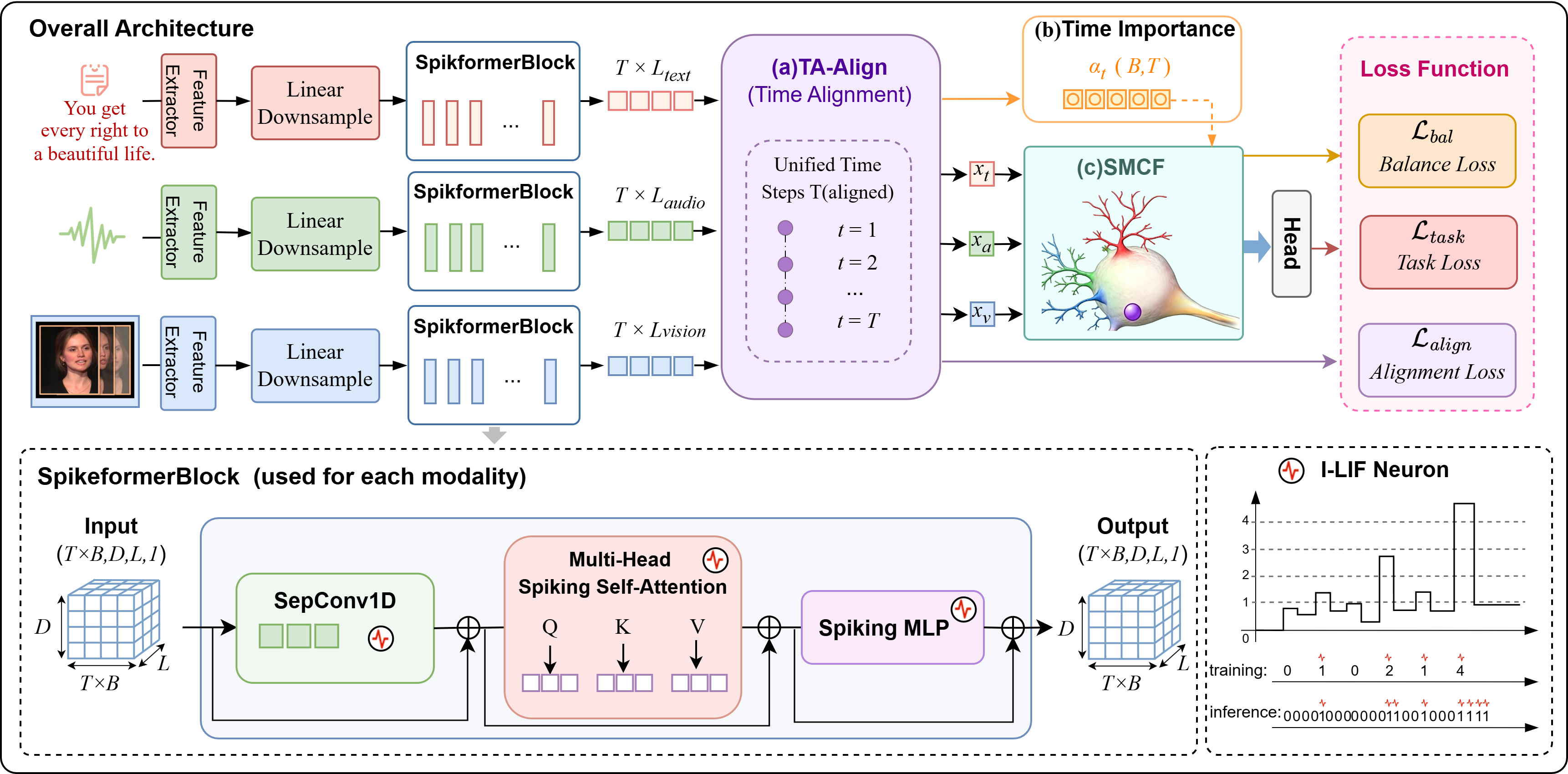}
\caption{\textbf{Overall hybrid spiking--dense architecture.}
\textbf{Top:} Modality-specific SpikformerBlocks encode linguistic, acoustic, and visual sequences using multi-valued spiking activations, after which TA-Align maps heterogeneous sequences onto $T$ unified spike steps and estimates step-wise importance weights $\boldsymbol{\alpha}$. SMCF performs compartment-segregated spiking fusion with continuous GRU recurrence before sentiment regression.
\textbf{Bottom:} Internal structure of the SpikformerBlock and the training/inference behavior of the I-LIF neuron.}
\label{fig:overall}
\end{figure*}

To overcome these bottlenecks, we draw computational inductive bias from the multi-compartmental organization of neocortical pyramidal neurons~\cite{Larkum2013,major2013active,polsky2004computational}. In biological pyramidal cells, apical dendrites receive top-down contextual modulations, basal dendrites process feedforward sensory streams, and the soma integrates perisomatic inputs, performing localized nonlinear integration within segregated branches before global action potential initiation. Translating this architectural principle into a neuromorphic fusion module, we propose \textbf{Spiking Multi-Compartment Fusion (SMCF)} within a principled \emph{hybrid spiking--dense} framework (Fig.~\ref{fig:overall}). By routing text, audio, and vision into dedicated apical, basal, and somatic pathways (Fig.~\ref{fig:trimodal-mcrnn}), SMCF enforces physical pathway isolation prior to spike generation, preventing dominant lexical currents from saturating weaker acoustic and visual channels.

Realizing compartmental spiking fusion for unaligned multimodal streams entails three technical challenges: (1) heterogeneous sequence lengths and temporal resolutions across modalities must be compressed onto a compact set of shared spike steps; (2) long-range temporal dependencies within each modality must be modeled using sparse spike activations without quadratic dense attention; and (3) fine-grained sentiment regression requires preserving continuous recurrent context across discrete spike steps. To address these, we introduce \textbf{TA-Align}, a shared-query temporal alignment module with text-anchored step importance weighting; modality-specific \textbf{SpikformerBlocks} combining depthwise temporal convolutions with linear spiking self-attention; and a lightweight continuous \textbf{GRU recurrent state} coupled to the apical pathway.

Our primary contributions are threefold:
\begin{itemize}
\item \textbf{Pioneering SNN-to-MSA Exploration:} To our knowledge, we present the first systematic investigation of spike-driven neural architectures for sentence-level continuous multimodal sentiment analysis on CMU-MOSI, CMU-MOSEI, and CH-SIMS, identifying and addressing \emph{Quantization-Amplified Modality Collapse}.
\item \textbf{Bio-Inspired Compartmental Fusion Architecture:} We formulate the \textbf{SMCF} module within a hybrid spiking--dense framework, combining segregated apical--basal--somatic dendritic routing, shared-query temporal alignment (TA-Align), and continuous GRU recurrence to preserve weak-modality cues and temporal context under spike quantization.
\item \textbf{Strong Fine-Grained Accuracy and Low Backend Energy:} Validated across three benchmarks and five random seeds, SMCF achieves state-of-the-art fine-grained accuracy (50.45\% Acc-7 on CMU-MOSI and 49.55\% Acc-5 on CH-SIMS) while maintaining competitive regression performance at a prediction-backend theoretical compute energy of only $0.39$~mJ per inference.
\end{itemize}

\section{Related Work}
\label{sec:related}

\subsection{Multimodal Sentiment Analysis}
Existing MSA frameworks can be categorized by how they integrate modality streams. Tensor-based methods (TFN~\cite{tfn}; LMF~\cite{liu2018efficient}) collapse temporal structure via outer products, whereas cross-modal attention networks (MulT~\cite{tsai2019multimodal}; UniMSE~\cite{hu2022unimse}) preserve sequential interactions through shared attention layers. Disentanglement and rebalancing frameworks (MISA~\cite{hazarika2020misa}; MMIM~\cite{han2021improving}; ConFEDE~\cite{yang-etal-2023-confede}; DLF~\cite{wang2025dlf}; EBMC~\cite{he2026ebmc}; SSU~\cite{sun2026ssu}) explicitly separate modality-shared and modality-specific subspaces or rebalance dominant gradients, while recent adaptive transformers (ALMT~\cite{zhang2023learning}), state-space models (MSAmba~\cite{he2025msamba}), and uncertainty-aware networks (DFMU~\cite{tang2025dfmu}) refine fusion dynamics. However, these methods rely on full-precision dense analog computation and converge into shared real-valued readouts. Under binary or low-bit spike quantization, shared integration pathways suffer severe membrane saturation where dominant textual signals suppress subtle acoustic and visual cues.

\subsection{SNN-Based Affective Computing}
Spiking networks have recently advanced in event-camera perception~\cite{fan2024sfod}, 3D scene understanding~\cite{qiu2025efficient}, and multimodal action recognition~\cite{ren2026language}. Within affective computing, TAAF-SNNs~\cite{shen2025spiking} mitigates bimodal imbalance via loss-level reweighting while retaining a single-path fusion structure. For discrete Emotion Recognition in Conversation (ERC), SpikEmo~\cite{yu2025spikemo}, BIG-FUSION~\cite{wang2025big}, and SMILE~\cite{SMILE} apply spiking attention to IEMOCAP, MELD, and a 7-class Ekman emotion subset of MOSEI. However, all inherit single-integration-point fusion topologies and target discrete emotion classification. To date, no prior spike-driven framework has addressed sentence-level continuous sentiment regression on CMU-MOSI, CMU-MOSEI, and CH-SIMS.

\subsection{Multi-Compartment Neural Models}
Neurophysiological studies establish that cortical pyramidal neurons process functionally distinct synaptic inputs within segregated apical and basal dendritic compartments before somatic spike generation~\cite{larkum2013cellular,poirazi2020illuminating,polsky2004computational}. \citet{sun2025spiking} introduced the spiking multi-compartment neuron (MCNode) to enhance long-term temporal memory in single-modality reinforcement learning. Extending multi-compartment neuronal dynamics from single-modality temporal memory to \emph{multimodal} fusion remains unexplored. SMCF leverages compartmental segregation as an architectural inductive bias to isolate heterogeneous modalities prior to spike thresholding.

\section{Method}
\label{sec:method}

\subsection{Problem Formulation and Pipeline Overview}
\label{sec:method:overview}
Given an utterance comprising linguistic ($\ell$), acoustic ($a$), and visual ($v$) streams, MSA predicts a continuous sentiment intensity score $\hat{y} \in \mathbb{R}$. To reconcile event-driven efficiency with fine-grained regression sensitivity, we adopt a \emph{hybrid spiking--dense} architecture (Fig.~\ref{fig:overall}) organized into four sequential stages following the forward computation flow:
\textbf{(1) Modality-Specific Spiking Encoding:} Pre-extracted modality features are linearly projected to hidden dimension $D$ and encoded by modality-specific \texttt{SpikformerBlocks} using multi-valued spike activations.
\textbf{(2) Cross-Modal Temporal Alignment (TA-Align):} Heterogeneous sequences of lengths $L_{\ell}, L_{a}, L_{v}$ are compressed onto $T$ unified spike steps via shared-query cross-attention, accompanied by text-anchored temporal importance weights $\boldsymbol{\alpha} \in \mathbb{R}^{B \times T}$.
\textbf{(3) Spiking Multi-Compartment Fusion (SMCF):} Aligned streams are routed into segregated apical, basal, and somatic pathways, modulated by $\boldsymbol{\alpha}$, and integrated by \texttt{MCNode} alongside a continuous GRU recurrent state $\mathbf{h}_t$.
\textbf{(4) Regression Readout and Joint Optimization:} Temporal spike statistics parameterize an MLP regression head and an uncertainty-aware loss, jointly trained with cross-modal contrastive alignment and compartment-balance regularizers.

\subsection{Modality-Specific Spiking Encoding}
\label{sec:method:encoder}
After linear downsampling to $\mathbf{X}^{i} \in \mathbb{R}^{B \times L_i \times D}$ ($i \in \{\ell, a, v\}$, where $B$ denotes batch size), each modality is processed by a dedicated \texttt{SpikformerBlock}~\cite{zhou2023spikformer,yao2025scaling} combining depthwise-separable 1D temporal convolution ($\operatorname{SepConv1D}$), linear spiking self-attention ($\operatorname{LSA}$), and a spiking feed-forward network ($\operatorname{SFFN}$):
\begin{equation}
\begin{aligned}
\mathbf{Z}^{i}_{1} &= \mathbf{X}^{i} + \operatorname{SepConv1D}^{i}(\mathbf{X}^{i}), \\
\mathbf{Z}^{i}_{2} &= \mathbf{Z}^{i}_{1} + \operatorname{LSA}^{i}(\mathbf{Z}^{i}_{1}), \\
\mathbf{H}^{i} &= \mathbf{Z}^{i}_{2} + \operatorname{SFFN}^{i}(\mathbf{Z}^{i}_{2}).
\end{aligned}
\end{equation}
Following SpikeYOLO~\cite{spikeyolo}, we employ integer-valued spike activations during training that unfold into binary spike trains over $M$ virtual steps during inference:
\begin{equation}
\mathcal{S}_{M}(x) = \frac{1}{M}\operatorname{round}\!\left(\operatorname{clip}(x, 0, M)\right),
\end{equation}
with $M=4$ across all experiments and straight-through estimator (STE) gradients. Within $\operatorname{LSA}$, spiking query, key, and value tensors are obtained via $\mathbf{Q} = \mathcal{S}_M(\operatorname{BN}(f_q(\mathbf{Z}_1^i)))$, $\mathbf{K} = \mathcal{S}_M(\operatorname{BN}(f_k(\mathbf{Z}_1^i)))$, and $\mathbf{V} = \mathcal{S}_M(\operatorname{BN}(f_v(\mathbf{Z}_1^i)))$, and attention is computed in linear $O(L_i D^2)$ complexity as
\begin{equation}
\operatorname{LSA}(\mathbf{Q},\mathbf{K},\mathbf{V}) = f_o\!\left[\mathcal{S}_{M}\!\left(\gamma\,\mathbf{Q}(\mathbf{K}^{\top}\mathbf{V})\right)\right],
\end{equation}
where $f_o$ is a linear output projection and $\gamma = D^{-1/2}$ is a fixed scaling factor preventing membrane overflow.

\begin{figure*}[t]
\centering
\includegraphics[width=\textwidth]{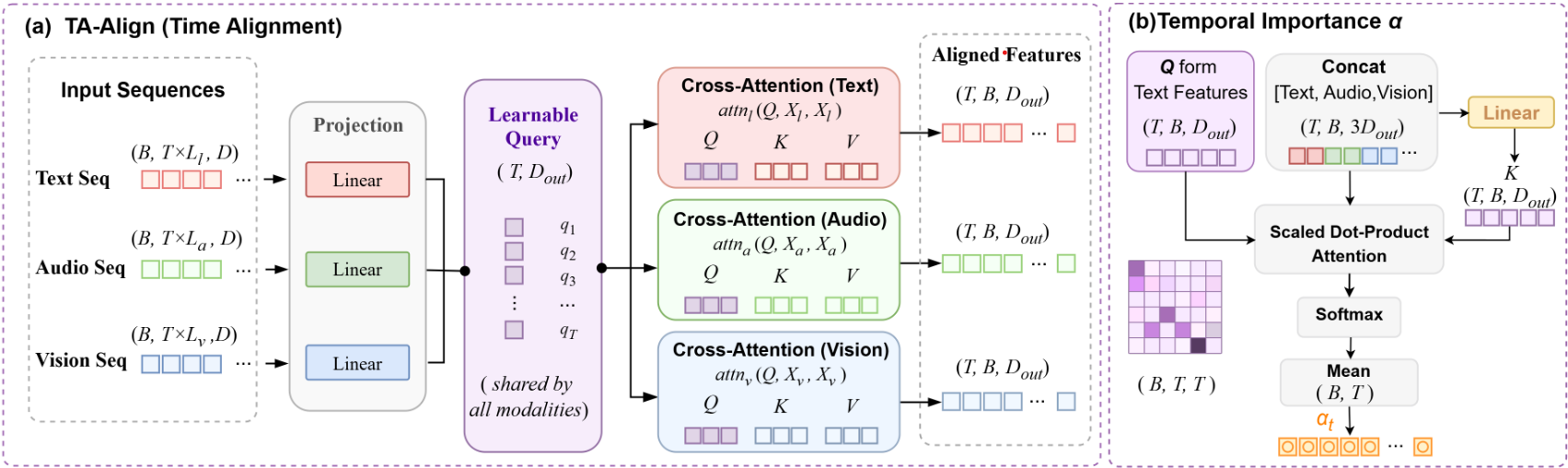}
\caption{\textbf{Architecture of TA-Align.}
(a) Shared-query cross-attention maps heterogeneous encoded sequences onto $T$ unified spike steps. (b) Text-anchored attention computes step-wise temporal importance weights $\boldsymbol{\alpha}\in\mathbb{R}^{B\times T}$.}
\label{fig:ta-align}
\end{figure*}

\subsection{TA-Align: Cross-Modal Temporal Alignment}
\label{sec:method:taalign}
Because linguistic, acoustic, and visual sequences have disparate lengths $L_m$ ($m \in \{\ell, a, v\}$), pairwise cross-modal attention incurs $O(L_i L_j D)$ complexity. As shown in Fig.~\ref{fig:ta-align}(a), we introduce a shared learnable query bank $\mathbf{E} \in \mathbb{R}^{T \times D}$ ($T=4$) that projects each encoded sequence $\mathbf{H}^{m} \in \mathbb{R}^{B \times L_m \times D}$ onto $T$ unified spike steps:
\begin{equation}
\mathbf{F}^{m} = \operatorname{CrossAttn}_{m}(\mathbf{E}, \mathbf{H}^{m}, \mathbf{H}^{m}) \in \mathbb{R}^{B \times T \times D}, \quad m \in \{\ell, a, v\},
\end{equation}
reducing alignment complexity to $O(T L_m D)$ per modality.

To weight informative spike steps without suppressing overall signal energy, we compute step-wise temporal importance $\boldsymbol{\alpha} \in \mathbb{R}^{B \times T}$ using the aligned linguistic stream as query anchor (Fig.~\ref{fig:ta-align}(b)):
\begin{equation}
\mathbf{A} = \frac{(\mathbf{W}_{q}\mathbf{F}^{\ell})\bigl(\mathbf{W}_{k}[\mathbf{F}^{\ell};\mathbf{F}^{a};\mathbf{F}^{v}]\bigr)^{\top}}{\sqrt{D}} \in \mathbb{R}^{B \times T \times T},
\end{equation}
\begin{equation}
\boldsymbol{\alpha} = \sum_{r=1}^{T} \operatorname{softmax}(\mathbf{A})_{:,r,:} \in \mathbb{R}^{B \times T},
\end{equation}
where $\operatorname{softmax}$ is normalized along the last temporal dimension. Summing across the $T$ linguistic query rows is mathematically equivalent to averaging attention rows and rescaling by $T$, yielding positive step weights with unit mean ($\frac{1}{T}\sum_{t=1}^T \alpha_{b,t} = 1$). Let $\mathbf{x}^{\ell}_t, \mathbf{x}^{a}_t, \mathbf{x}^{v}_t \in \mathbb{R}^{B \times D}$ denote the $t$-th temporal slice of $\mathbf{F}^{\ell}, \mathbf{F}^{a}, \mathbf{F}^{v}$, and $\alpha_t \in \mathbb{R}^{B \times 1}$ the corresponding step importance.

\subsection{SMCF: Spiking Multi-Compartment Fusion}
\label{sec:method:smcf}
\paragraph{Computational Inductive Bias.}
In single-compartment spiking fusion, summing modality currents into a single membrane state allows high-amplitude textual activations to saturate the firing threshold, masking weaker acoustic and visual cues. Inspired by dendritic compartmentalization in pyramidal neurons~\cite{polsky2004computational,Larkum2013}, SMCF enforces segregated sub-threshold processing prior to somatic spiking. By default, linguistic features (combined with recurrent context) are routed to the \emph{apical} compartment (top-down contextual modulation), acoustic features to the \emph{basal} compartment (feedforward sensory drive), and visual features to the \emph{somatic} compartment. Exhaustive permutation experiments across all $3!=6$ modality-to-compartment assignments (Appendix~C) confirm that physical pathway segregation---rather than any rigid biological correspondence---drives the primary performance gain, with the default T-A-V assignment achieving the strongest overall balance.

\paragraph{Compartmental Modulation and MCNode Integration.}
At spike step $t \in \{1, \dots, T\}$, the three modality pathways are projected independently as
\begin{equation}
\mathbf{a}_t = \mathbf{W}_a[\mathbf{x}^{\ell}_t; \mathbf{h}_{t-1}], \quad
\mathbf{b}_t = \mathbf{W}_b\mathbf{x}^{a}_t, \quad
\mathbf{s}_t = \mathbf{W}_s\mathbf{x}^{v}_t,
\end{equation}
where $\mathbf{h}_{t-1} \in \mathbb{R}^{B \times D}$ is the continuous recurrent hidden state. To compute adaptive cross-compartment modulation without collapsing individual pathways, we form a shared summary vector
\begin{equation}
\mathbf{c}_t = \frac{1}{3}\sum_{i \in \{s,b,a\}} \phi(\mathbf{p}^{(i)}_t), \quad
\mathbf{p}^{(s)}_t = \mathbf{s}_t,\; \mathbf{p}^{(b)}_t = \mathbf{b}_t,\; \mathbf{p}^{(a)}_t = \mathbf{a}_t,
\end{equation}
where $\phi(\cdot)$ consists of a linear layer followed by LayerNorm and GELU activation. Sample-level compartment weights $\mathbf{m}_t \in \Delta^2$ and a feature-wise temporal gate $\mathbf{g}_t \in \mathbb{R}^{B \times D}$ are derived as
\begin{equation}
\mathbf{m}_t = \operatorname{softmax}(\mathbf{W}_m \mathbf{c}_t), \quad
\mathbf{g}_t = \sigma\!\left(f_{\mathrm{gate}}(\mathbf{c}_t) \odot \alpha_t\right),
\end{equation}
where $\sigma(\cdot)$ is the logistic sigmoid and $f_{\mathrm{gate}}$ is a two-layer MLP. Each compartment pathway is residually modulated while preserving its segregated identity:
\begin{equation}
\widetilde{\mathbf{p}}^{(i)}_t = \mathbf{p}^{(i)}_t \odot \left(1 + m^{(i)}_t\right) \odot \mathbf{g}_t, \quad i \in \{s,b,a\}.
\end{equation}

Following compartment-specific population normalization ($\widehat{\mathbf{s}}_t, \widehat{\mathbf{b}}_t, \widehat{\mathbf{a}}_t = \operatorname{PopNorm}(\widetilde{\mathbf{s}}_t, \widetilde{\mathbf{b}}_t, \widetilde{\mathbf{a}}_t)$), the three currents enter the spiking multi-compartment neuron (\texttt{MCNode})~\cite{sun2025spiking}. Specifically, each compartment maintains an independent leaky membrane potential updated via
\begin{equation}
\begin{aligned}
\mathbf{u}^{(a)}_t &= \tau_a \mathbf{v}^{(a)}_{t-1} + \widehat{\mathbf{a}}_t, \\
\mathbf{u}^{(b)}_t &= \tau_b \mathbf{v}^{(b)}_{t-1} + \widehat{\mathbf{b}}_t, \\
\mathbf{u}^{(s)}_t &= \tau_s \mathbf{v}^{(s)}_{t-1} + \widehat{\mathbf{s}}_t + \beta_a \tanh(\mathbf{u}^{(a)}_t) + \beta_b \tanh(\mathbf{u}^{(b)}_t),
\end{aligned}
\end{equation}
where $\tau_a, \tau_b, \tau_s \in (0,1)$ are membrane decay factors and $\beta_a, \beta_b$ control dendritic-to-somatic coupling. Binary somatic spikes are emitted via the Heaviside step function $\Theta(\cdot)$ with threshold $V_{\mathrm{th}} = 0.5$, followed by soft membrane reset:
\begin{equation}
\mathbf{o}_t = \Theta(\mathbf{u}^{(s)}_t - V_{\mathrm{th}}) \in \{0,1\}^{B \times D}, \quad
\mathbf{v}^{(i)}_t = \mathbf{u}^{(i)}_t - \mathbf{o}_t V_{\mathrm{th}} \quad (i \in \{s,b,a\}).
\end{equation}
After $T$ spike steps, the mean firing rate representation $\boldsymbol{\mu}_o$ and spike-derived epistemic/temporal uncertainty $\log\sigma_o^2$ are computed as
\begin{equation}
\boldsymbol{\mu}_o = \frac{1}{T}\sum_{t=1}^{T}\mathbf{o}_t, \quad
\log\sigma_o^2 = \log\!\left(\frac{1}{D}\sum_{d=1}^{D}\operatorname{Var}_{t}[o_{t,d}] + \epsilon\right),
\label{eq:uncertainty}
\end{equation}
and $\boldsymbol{\mu}_o$ is passed to a two-layer MLP head to predict sentiment intensity $\hat{y}$.

\paragraph{Continuous Recurrent State.}
Reusing binary spikes $\mathbf{o}_{t-1}$ as recurrent feedback discards fine-grained amplitude nuances across steps. To counteract discrete step-wise attenuation while maintaining binary spike emission at the fusion output, a lightweight continuous GRU cell updates a hidden state from the mean modulated compartment input:
\begin{equation}
\mathbf{h}_t = \operatorname{GRUCell}\!\left(\frac{\widetilde{\mathbf{s}}_t + \widetilde{\mathbf{b}}_t + \widetilde{\mathbf{a}}_t}{3}, \mathbf{h}_{t-1}\right),
\end{equation}
introducing $6D^2 + 6D$ parameters and feeding into $\mathbf{a}_{t+1}$ at the next spike step.

\subsection{Training Objectives}
\label{sec:method:loss}
The framework is optimized end-to-end with a composite objective combining uncertainty-aware regression, cross-modal contrastive alignment, and compartment-activity balancing:
\begin{equation}
\mathcal{L} = \mathcal{L}_{\mathrm{task}} + \lambda_{\mathrm{align}}\mathcal{L}_{\mathrm{align}} + \lambda_{\mathrm{bal}}\mathcal{L}_{\mathrm{bal}}.
\end{equation}
\paragraph{Uncertainty-Aware Task Loss.}
Bounding $s = \log\sigma_o^2$ via $\bar{s} = \operatorname{clip}(s, s_{\min}, s_{\max})$, we define
\begin{equation}
\mathcal{L}_{\mathrm{task}} = \mathbb{E}\!\left[\rho(y - \hat{y})\left(\eta e^{-\bar{s}} + 1 - \eta\right) + \eta\bar{s}\right],
\end{equation}
where $\rho(\cdot)$ is the SmoothL1 loss and $\eta \in [0,1]$ weights the spike-variance uncertainty term.

\paragraph{Label-Anchored Contrastive Alignment.}
To align cross-modal semantics prior to compartmental routing, supervised contrastive loss is applied to temporally pooled aligned representations $\mathbf{f}^m = \frac{1}{T}\sum_{t=1}^T \mathbf{F}^m_{:,t,:}$:
\begin{equation}
\mathcal{L}_{\mathrm{align}} = \frac{1}{3}\sum_{(m_1,m_2)\in\mathcal{P}} \mathcal{L}_{\mathrm{pair}}\!\left(\mathbf{f}^{m_1}, \mathbf{f}^{m_2}; \mathbf{y}^{\mathrm{pol}}\right),
\end{equation}
where $\mathcal{P}=\{(\ell,a),(\ell,v),(a,v)\}$ and $\mathbf{y}^{\mathrm{pol}}=\mathbb{I}[y>0]$.

\paragraph{Compartment Balance Regularization.}
To prevent any single dendritic pathway from dominating activation scales, we penalize variance across mean absolute compartment activations:
\begin{equation}
A^{c} = \frac{1}{TBD}\sum_{t=1}^{T}\sum_{b=1}^{B}\sum_{d=1}^{D}\left|\widetilde{p}^{(c)}_{t,b,d}\right|, \quad
\mathcal{L}_{\mathrm{bal}} = \operatorname{Var}(A^{s}, A^{b}, A^{a}),
\end{equation}
where $B$ denotes batch size.

\begin{table*}[t]
\centering
\small
\setlength{\tabcolsep}{3pt}
\begin{tabular}{l|ccccc|ccccc}
\toprule
{\textbf{Models}}
& \multicolumn{5}{c|}{\textbf{CMU-MOSI}} 
& \multicolumn{5}{c}{\textbf{CMU-MOSEI}} \\
\cmidrule(lr){2-6}\cmidrule(lr){7-11}
 & Acc-2 (H0/N0)$\uparrow$ & F1 (H0/N0)$\uparrow$ & Acc-7$\uparrow$ & MAE$\downarrow$ & Corr$\uparrow$ 
 & Acc-2 (H0/N0)$\uparrow$ & F1 (H0/N0)$\uparrow$ & Acc-7$\uparrow$ & MAE$\downarrow$ & Corr$\uparrow$ \\
\midrule
TFN\venue{EMNLP'17}    & --/80.80     & --/80.70     & 34.90 & 0.901 & 0.698 & 78.50/81.89 & 78.96/81.74 & 51.60 & 0.573 & 0.717 \\
LMF\venue{ACL'18}      & --/82.50     & --/82.40     & 33.20 & 0.917 & 0.695 & 80.54/83.48 & 80.94/83.36 & 51.59 & 0.576 & 0.717 \\
MulT\venue{ACL'19}     & --/83.00     & --/82.80     & 40.00 & 0.871 & 0.698 & 81.15/84.63 & 81.56/84.52 & 52.84 & 0.559 & 0.733 \\
MISA\venue{ACM MM'20}  & 81.80/83.40  & 81.70/83.60  & 42.30 & 0.783 & 0.776 & 83.60/85.50 & 83.80/85.30 & 52.20 & 0.555 & 0.756 \\
MMIM\venue{EMNLP'21}   & 84.14/86.06  & 84.00/85.98  & 46.65 & 0.700 & 0.800 & 82.24/85.97 & 82.66/85.94 & 54.24 & 0.526 & 0.772 \\
Self-MM\venue{AAAI'21} & 82.54/84.77  & 83.68/84.91  & 45.79 & 0.712 & 0.795 & 82.68/84.96 & 82.95/84.96 & 53.46 & 0.529 & 0.767 \\
HyCon\venue{TAC'22}    & --/85.20     & --/85.10     & 46.60 & 0.713 & 0.790 & --/85.40    & --/85.60    & 52.80 & 0.601 & 0.776 \\
UniMSE\venue{EMNLP'22} & 85.85/86.90  & 85.83/86.42  & 48.68 & 0.691 & 0.809 & 85.36/87.50 & 85.79/87.46 & 54.39 & 0.523 & 0.773 \\
ConFEDE\venue{ACL'23}  & 84.21/85.61  & 84.23/85.62  & 43.12 & 0.737 & 0.784 & 82.34/86.07 & 82.36/86.09 & 54.25 & 0.524 & 0.774 \\
ALMT*\venue{EMNLP'23}  & 83.09/85.06  & 83.08/84.89  & 47.96 & 0.714 & 0.790 & 84.37/86.30 & 84.13/86.24 & 53.29 & 0.538 & 0.771 \\
HyDiscGAN\venue{IJCAI'24}& 84.10/86.70& 83.70/86.30  & 43.20 & 0.749 & 0.782 & 81.90/86.30 & 82.10/86.20 & 54.40 & 0.533 & 0.761 \\
CLGSI\venue{NAACL'24}  & 83.97/86.43  & 83.63/86.25  & 47.96 & 0.703 & 0.790 & 84.01/86.32 & 84.21/86.18 & 54.56 & 0.532 & 0.763 \\
EMOE\venue{CVPR'25}    & --/85.40     & --/85.40     & 47.70 & 0.710 & --    & --/--       & --/85.30    & 54.10 & 0.536 & --    \\
DFMU\venue{IJCAI'25}   & 85.78/\textbf{87.66} & \textbf{86.01/87.68} & 49.45 & 0.700 & 0.805 & 85.65/\textbf{87.59} & 85.61/\textbf{87.63} & 54.50 & 0.513 & 0.780 \\
MSAmba\venue{AAAI'25}  & \textbf{85.99}/87.43 & 85.99/87.40 & 49.67 & 0.707 & 0.809 & \textbf{85.78}/86.86 & \textbf{85.99}/86.93 & 54.21 & \textbf{0.507} & \textbf{0.796} \\
DBR\venue{arXiv'26}    & --/86.87     & --/86.83     & 49.26 & \textbf{0.681} & \textbf{0.811} & --/86.73 & --/86.78 & \textbf{55.62} & 0.526 & 0.788 \\
\midrule
\textbf{SMCF (Ours)}   & 84.23/86.14  & 84.15/85.95  & \textbf{50.45} & 0.700 & 0.798 & 84.33/86.11 & 84.44/85.99 & 54.64 & 0.528 & 0.776 \\
\bottomrule
\end{tabular}
\caption{Comparison on CMU-MOSI and CMU-MOSEI between SMCF (hybrid spiking--dense) and existing full-precision ANN methods. Results marked with $^{*}$ are reproduced in our environment.}
\label{tab:main_results}
\end{table*}

\begin{table}[t]
\centering
\small
\setlength{\tabcolsep}{4pt}
\begin{tabular}{lcccccc}
\toprule
\textbf{Models} & Acc-5$\uparrow$ & Acc-3$\uparrow$ & Acc-2$\uparrow$ & F1$\uparrow$ & MAE$\downarrow$ & Corr$\uparrow$ \\
\midrule
TFN     & 39.30 & 65.12 & 78.38 & 78.62 & 0.432 & 0.591 \\
LMF     & 40.53 & 64.68 & 77.77 & 77.88 & 0.441 & 0.576 \\
MulT    & 37.94 & 64.77 & 78.56 & 79.66 & 0.453 & 0.564 \\
MISA    & --    & --    & 76.54 & 76.59 & 0.447 & 0.563 \\
Self-MM & 41.53 & 65.47 & 80.04 & 80.44 & 0.425 & 0.595 \\
EAU     & --    & 64.31 & 78.98 & 79.35 & 0.501 & 0.605 \\
TMSC    & 44.37 & 65.85 & 80.42 & 80.33 & 0.414 & 0.608 \\
ConFEDE & 46.34 & --    & 81.05 & 81.13 & \textbf{0.377} & \textbf{0.655} \\
ALMT*   & 44.63 & 65.57 & 79.86 & 80.01 & 0.426 & 0.596 \\
CLGSI   & 45.95 & --    & 81.18 & 80.59 & 0.408 & 0.634 \\
DFMU    & 46.13 & \textbf{68.96} & 81.32 & \textbf{81.91} & 0.399 & 0.620 \\
MSAmba  & 47.17 & 68.83 & \textbf{82.30} & 81.75 & 0.403 & 0.646 \\
\midrule
\textbf{SMCF (Ours)} & \textbf{49.55} & 68.75 & 81.25 & 80.51 & 0.397 & 0.614 \\
\bottomrule
\end{tabular}
\caption{Comparison on CH-SIMS between SMCF and existing ANN-based methods.}
\label{tab:sims_main}
\end{table}

\section{Experiments}
\label{sec:exp}

\subsection{Experimental Settings}
\label{sec:exp:datasets}
\paragraph{Datasets and Metrics.}
We evaluate SMCF on three standard MSA benchmarks: CMU-MOSI~\citep{zadeh2016mosi}, CMU-MOSEI~\citep{zadeh2018multimodal}, and CH-SIMS~\citep{yu2020ch}. For CMU-MOSI and CMU-MOSEI, we report binary accuracy (Acc-2) and F1 under Has0 and Non0 settings, alongside seven-class accuracy (Acc-7), Mean Absolute Error (MAE), and Pearson correlation (Corr). For CH-SIMS, we report Acc-5, Acc-3, Acc-2, F1, MAE, and Corr.

\paragraph{Implementation Details.}
Following ALMT~\citep{zhang2023learning}, we utilize pretrained BERT embeddings for text alongside standard benchmark acoustic and visual descriptors projected to $D=128$. Models are trained with AdamW~\citep{Loshchilov2017DecoupledWD} ($1\times10^{-5}$ learning rate for BERT, $5\times10^{-4}$ for remaining parameters) for 200 epochs with $T=4$ spike steps and $M=4$ quantization levels. Checkpoints are selected by lowest validation MAE. Complete hyperparameter configurations are detailed in the Appendix.

\subsection{Main Results}
\label{sec:exp:main}
Tables~\ref{tab:main_results} and~\ref{tab:sims_main} compare SMCF against representative full-precision ANN baselines. Despite utilizing discrete spike activations across its modality encoders and multi-compartment fusion module, SMCF achieves superior fine-grained ordinal classification performance. Specifically, SMCF attains the highest reported Acc-7 of \textbf{50.45\%} on CMU-MOSI (surpassing MSAmba by $+0.78$ points) and the highest Acc-5 of \textbf{49.55\%} on CH-SIMS (outperforming MSAmba by $+2.38$ points and ConFEDE by $+3.21$ points). On CMU-MOSEI, SMCF achieves an Acc-7 of \textbf{54.64\%}, outperforming established ANN models such as DFMU ($54.50\%$) and CLGSI ($54.56\%$) while remaining competitive with DBR ($55.62\%$). Across continuous regression metrics, SMCF delivers competitive MAE ($0.700$ on MOSI, $0.528$ on MOSEI, and $0.397$ on CH-SIMS, second only to ConFEDE's $0.377$ among listed baselines), confirming that compartmental spiking fusion preserves fine-grained affective nuances without sacrificing regression stability.

\begin{table}[t]
\centering\small
\setlength{\tabcolsep}{3.5pt}
\begin{tabular}{lcccc}
\toprule
Method & MOSI Acc-7$\uparrow$ & MOSEI Acc-7$\uparrow$ & CH-SIMS Acc-5$\uparrow$ & SIMS MAE$\downarrow$ \\
\midrule
ALMT$^*$    & $45.26 \pm 0.83$ & $53.44 \pm 0.23$ & $43.22 \pm 0.97$ & $0.418$ \\
ConFEDE$^*$ & $42.86 \pm 0.90$ & $52.67 \pm 0.55$ & $45.88 \pm 1.46$ & $\mathbf{0.386}$ \\
\textbf{SMCF} & $\mathbf{49.48 \pm 0.88}$ & $\mathbf{53.93 \pm 0.43}$ & $\mathbf{47.48 \pm 1.07}$ & $0.402$ \\
\bottomrule
\end{tabular}
\caption{Multi-seed statistical comparison (mean $\pm$ SD across 5 random seeds: 7, 10, 42, 123, 2027) under an identical experimental environment.}
\label{tab:multiseed}
\end{table}

\paragraph{Multi-Seed Statistical Reliability.}
To verify that fine-grained improvements are statistically robust rather than artifacts of random initialization, Table~\ref{tab:multiseed} reports 5-seed evaluations (seeds 7, 10, 42, 123, 2027) comparing SMCF against reproduced ALMT and ConFEDE baselines under identical environments. SMCF consistently outperforms both ANN baselines on average fine-grained accuracy across all three datasets ($+4.22$ points over ALMT on MOSI Acc-7, $+0.49$ on MOSEI Acc-7, and $+1.60$ over ConFEDE on CH-SIMS Acc-5).

\subsection{Ablation Studies and Mechanism Verification}
\label{sec:exp:ablation}

\paragraph{Fusion Topology and Parameter-Matched Controls.}
Table~\ref{tab:fusion_matched} isolates the impact of multi-compartment segregation on CMU-MOSEI against single-path spiking fusion (\textsc{sum}/\textsc{concat}), parameter-matched gated/multi-branch controls, and a \textsc{non-spiking SMCF} variant replacing \texttt{MCNode} with continuous GELU integration. SMCF achieves the highest Acc-7 ($54.64\%$) and lowest MAE ($0.528$) with the \emph{fewest} non-BERT parameters ($1.50$~M). Notably, introducing three-compartment topology (\textsc{non-spiking SMCF}, $53.72\%$) improves over single-path fusion ($53.19\%$), while coupling compartmental segregation with spike-driven dynamics (\textbf{SMCF}, $54.64\%$) yields an additional $+0.92$ Acc-7 gain alongside sparse event-driven computation.

\begin{table}[t]
\centering\small
\setlength{\tabcolsep}{4pt}
\begin{tabular}{lcccc}
\toprule
Variant & \#Param(M) & Acc-7$\uparrow$ & MAE$\downarrow$ & Corr$\uparrow$ \\
\midrule
Single-path (sum)     & 1.67 & 53.19 & 0.541 & 0.757 \\
Single-path (concat)  & 1.72 & 51.99 & 0.539 & 0.761 \\
Matched gated         & 1.72 & 52.95 & 0.536 & 0.766 \\
Matched multi-branch  & 1.72 & 53.08 & 0.534 & 0.770 \\
Non-spiking SMCF      & 1.67 & 53.72 & 0.533 & 0.766 \\
\textbf{SMCF}         & \textbf{1.50} & \textbf{54.64} & \textbf{0.528} & \textbf{0.776} \\
\bottomrule
\end{tabular}
\caption{Fusion topology and parameter-matched controls on CMU-MOSEI (non-BERT parameters).}
\label{tab:fusion_matched}
\end{table}

\begin{table}[t]
\centering\small
\setlength{\tabcolsep}{1pt}
\begin{tabular}{lcccc}
\toprule
Fusion Topology & Full (Unquant.) & FR = 2.0\% & FR = 1.0\% & FR = 0.25\% \\
\midrule
Single-path (sum) & 0.420 & 0.464 & 0.509 & 0.565 \\
\textbf{SMCF}     & \textbf{0.410} & \textbf{0.428} & \textbf{0.472} & \textbf{0.552} \\
\bottomrule
\end{tabular}
\caption{Spike-sparsity stress test on CH-SIMS (MAE$\downarrow$, averaged across seeds 10, 17, 47). Under decreasing target firing rates (FR), SMCF resists quantization-induced degradation significantly better than single-path spiking fusion.}
\label{tab:sparsity_stress}
\end{table}

\paragraph{Weak-Modality Retention under Spike Sparsity and Modality Masking.}
To directly test whether compartmental isolation prevents weak-modality collapse under spike quantization, we conduct two diagnostic probes on CH-SIMS:
\textbf{(1) Spike-Sparsity Stress Test (Table~\ref{tab:sparsity_stress}):} As target firing rates are tightened from $2.0\%$ down to $0.25\%$, single-path fusion suffers rapid MAE degradation ($0.420 \to 0.464 \to 0.509 \to 0.565$), whereas SMCF maintains consistently lower error across all sparsity regimes ($0.410 \to 0.428 \to 0.472 \to 0.552$).
\textbf{(2) Modality-Masking Sensitivity:} When acoustic or visual inputs are masked at test time on CH-SIMS, SMCF's MAE increases substantially from $0.414$ to $0.488$ (audio masked) and $0.587$ (vision masked), whereas single-path summation shows virtually zero sensitivity ($0.439 \to 0.437 / 0.436$) because its predictions rely almost exclusively on text (both models degrade to $0.592$ when text is masked). This confirms that SMCF actively utilizes non-dominant acoustic and visual cues that are otherwise drowned out in shared-pathway spiking fusion.

\subsection{Analysis}
\label{sec:exp:analysis}

\subsubsection{Compartment-Wise Gradient Dynamics}
\label{sec:exp:analysis:gradflow}
\begin{figure}[t]
\centering
\includegraphics[width=\linewidth]{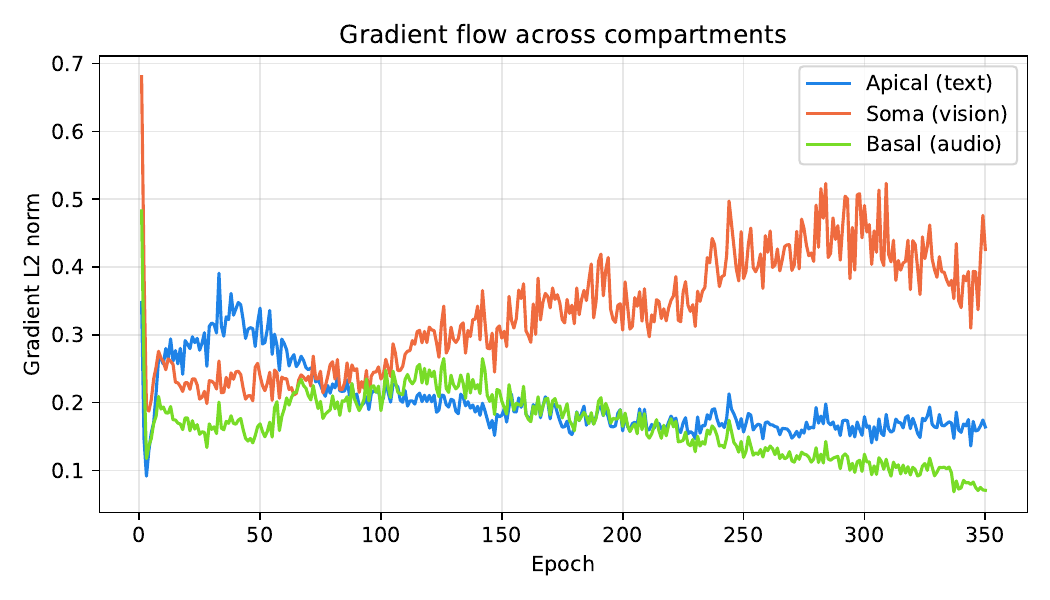}
\caption{Compartment-wise projection gradient $L_2$ norms on CMU-MOSI across training epochs (excluding the initial epoch 0 transient for scale readability).}
\label{fig:gradflow}
\end{figure}

Figure~\ref{fig:gradflow} tracks the gradient $L_2$ norms of the apical (text), basal (audio), and somatic (vision) projection layers during training on CMU-MOSI (excluding the initial warm-up spike at epoch 0 for visual clarity). Rather than collapsing into a single text-dominated trajectory, all three compartments maintain active, distinguishable optimization dynamics throughout training, demonstrating that compartmental routing preserves inspectable per-modality gradient flow.

\subsubsection{Prediction-Backend Computational Efficiency}
\label{sec:exp:analysis:efficiency}
Table~\ref{tab:efficiency} reports parameter counts and theoretical inference energy for the multimodal fusion backend (excluding pretrained BERT and front-end feature extractors, which are shared across compared baselines) on CMU-MOSI using standard 45-nm CMOS energy metrics ($4.6$~pJ/MAC, $0.9$~pJ/AC). Within this prediction backend, SMCF requires $1.50$~M parameters and consumes only \textbf{0.39~mJ} in pure compute energy---a $6.1\times$ reduction compared to MulT ($2.37$~mJ) and $35\%$ lower than the state-space baseline MSAmba ($0.60$~mJ), while achieving superior Acc-7 ($50.45\%$). Including off-chip weight memory access overhead, total backend energy is $1.15$~mJ (detailed per-module breakdown across Equations~(1)--(17) is provided in Appendix~D).

\begin{table}[t]
\centering\small
\setlength{\tabcolsep}{5pt}
\begin{tabular}{lccc}
\toprule
Method & Params (M) & Backend Compute Energy (mJ) & Acc-7$\uparrow$ \\
\midrule
MulT$^*$      & 2.57 & 2.37 & 40.00 \\
MISA$^*$      & 1.14 & 19.58 & 42.30 \\
ALMT$^*$      & 2.60 & 20.98 & 47.96 \\
MSAmba        & 1.41 & 0.60 & 49.67 \\
\midrule
\textbf{SMCF} & \textbf{1.50} & \textbf{0.39} & \textbf{50.45} \\
\bottomrule
\end{tabular}
\caption{Estimated prediction-backend efficiency--accuracy trade-off on CMU-MOSI (excluding shared BERT/feature extractors) under 45-nm CMOS accounting ($4.6$~pJ/MAC, $0.9$~pJ/AC).}
\label{tab:efficiency}
\end{table}

\section{Conclusion}
We presented \textbf{Spiking Multi-Compartment Fusion (SMCF)}, the first spike-driven framework tailored for sentence-level continuous multimodal sentiment analysis. By routing linguistic, acoustic, and visual streams into segregated apical, basal, and somatic dendritic compartments alongside shared-query temporal alignment (TA-Align) and a continuous GRU recurrent state, SMCF effectively mitigates \emph{Quantization-Amplified Modality Collapse} while preserving temporal context. Experiments across CMU-MOSI, CMU-MOSEI, and CH-SIMS demonstrate state-of-the-art fine-grained classification accuracy, strong robustness under spike sparsity, and low prediction-backend compute energy ($0.39$~mJ). Because the current architecture remains a hybrid spiking--dense system relying on pretrained BERT encoders and dense alignment/GRU operations, future work will explore fully event-driven front-end encoders and deployment on neuromorphic hardware.

\bibliography{aaai2027}

@inproceedings{tfn,
  author = {Zadeh, Amir and Chen, Minghai and Poria, Soujanya and Cambria, Erik and Morency, Louis-Philippe},
  title = {Tensor Fusion Network for Multimodal Sentiment Analysis},
  booktitle = {Proceedings of the 2017 Conference on Empirical Methods in Natural Language Processing},
  pages = {1103--1114},
  year = {2017},
  doi = {10.18653/v1/D17-1115}
}

@inproceedings{hazarika2020misa,
  title={Misa: Modality-invariant and-specific representations for multimodal sentiment analysis},
  author={Hazarika, Devamanyu and Zimmermann, Roger and Poria, Soujanya},
  booktitle={Proceedings of the 28th ACM international conference on multimedia},
  pages={1122--1131},
  year={2020}
}

@inproceedings{yu2021learning,
  title={Learning modality-specific representations with self-supervised multi-task learning for multimodal sentiment analysis},
  author={Yu, Wenmeng and Xu, Hua and Yuan, Ziqi and Wu, Jiele},
  booktitle={Proceedings of the AAAI conference on artificial intelligence},
  volume={35},
  pages={10790--10797},
  year={2021}
}

@article{Larkum2013,
  title={Active Properties of Neocortical Pyramidal Neuron Dendrites},
  author={Major, Guy and Larkum, Matthew E. and Schiller, Jackie},
  journal={Annual Review of Neuroscience},
  volume={36},
  pages={1--24},
  year={2013},
  publisher={Annual Reviews},
  doi={10.1146/annurev-neuro-062111-150343}
}

@inproceedings{zhang2023learning,
  title={Learning language-guided adaptive hyper-modality representation for multimodal sentiment analysis},
  author={Zhang, Haoyu and Wang, Yu and Yin, Guanghao and Liu, Kejun and Liu, Yuanyuan and Yu, Tianshu},
  booktitle={Proceedings of the 2023 Conference on Empirical Methods in Natural Language Processing},
  pages={756--767},
  year={2023}
}

@inproceedings{fan2024sfod,
  title={Sfod: Spiking fusion object detector},
  author={Fan, Yimeng and Zhang, Wei and Liu, Changsong and Li, Mingyang and Lu, Wenrui},
  booktitle={Proceedings of the IEEE/CVF Conference on Computer Vision and Pattern Recognition},
  pages={17191--17200},
  year={2024}
}

@inproceedings{qiu2025efficient,
  title={Efficient 3d recognition with event-driven spike sparse convolution},
  author={Qiu, Xuerui and Yao, Man and Zhang, Jieyuan and Chou, Yuhong and Qiao, Ning and Zhou, Shibo and Xu, Bo and Li, Guoqi},
  booktitle={Proceedings of the AAAI Conference on Artificial Intelligence},
  volume={39}, 
  pages={20086--20094},
  year={2025}
}

@inproceedings{zadeh2016mosi,
  title={Multimodal Sentiment Intensity Analysis in Videos: Facial Gestures and Verbal Messages},
  author={Zadeh, Amir and Chen, Minghai and Poria, Soujanya and Cambria, Erik and Morency, Louis-Philippe},
  booktitle={IEEE Intelligent Systems},
  year={2016}
}

@inproceedings{tang2025dfmu,
  title={DFMU: Distribution-based Framework for Modeling Aleatoric Uncertainty in Multimodal Sentiment Analysis},
  author={Tang, Chen and Shen, Tingrui and Gong, Xinrong and Zhao, Chong and Zhang, Tong},
  booktitle={Proceedings of the Thirty-Fourth International Joint Conference on Artificial Intelligence},
  pages={8250--8258},
  year={2025}
}

@article{ren2026language,
  title={Language-Guided Multimodal Spiking Neural Networks for Event-Based Action Recognition},
  author={Ren, Ziliang and Chen, Jiaqi and Wu, Fuxiang and Zhang, Qieshi and Cheng, Jun},
  journal={IEEE Transactions on Multimedia},
  year={2026},
  publisher={IEEE}
}

@INPROCEEDINGS{SMILE,
  author={Guo, Ming and Li, Wenrui and Wang, Chao and Ge, Yuxin and Wang, Chongjun},
  booktitle={2024 IEEE International Conference on Multimedia and Expo (ICME)}, 
  title={Smile: Spiking Multi-Modal Interactive Label-Guided Enhancement Network for Emotion Recognition}, 
  year={2024},
  volume={},
  number={},
  pages={1-6},
  doi={10.1109/ICME57554.2024.10688152}}

@article{fang2023spikingjelly,
  title={Spikingjelly: An open-source machine learning infrastructure platform for spike-based intelligence},
  author={Fang, Wei and Chen, Yanqi and Ding, Jianhao and Yu, Zhaofei and Masquelier, Timoth{\'e}e and Chen, Ding and Huang, Liwei and Zhou, Huihui and Li, Guoqi and Tian, Yonghong},
  journal={Science Advances},
  volume={9},
  number={40},
  pages={eadi1480},
  year={2023},
  publisher={American Association for the Advancement of Science}
}

@inproceedings{wang2025big,
  title={Big-fusion: Brain-inspired global-local context fusion framework for multimodal emotion recognition in conversations},
  author={Wang, Yusong and Fang, Xuanye and Yin, Huifeng and Li, Dongyuan and Li, Guoqi and Xu, Qi and Xu, Yi and Zhong, Shuai and Xu, Mingkun},
  booktitle={Proceedings of the AAAI Conference on Artificial Intelligence},
  volume={39},
  pages={1574--1582},
  year={2025}
}

@inproceedings{yu2025spikemo,
  title={SpikEmo: enhancing emotion recognition with spiking temporal dynamics in conversations},
  author={Yu, Xiaomin},
  booktitle={2025 International Joint Conference on Neural Networks (IJCNN)},
  pages={1--7},
  year={2025},
  organization={IEEE}
}

@inproceedings{shen2025spiking,
  title={Spiking neural networks with temporal attention-guided adaptive fusion for imbalanced multi-modal learning},
  author={Shen, Jiangrong and Xie, Yulin and Xu, Qi and Pan, Gang and Tang, Huajin and Chen, Badong},
  booktitle={Proceedings of the 33rd ACM International Conference on Multimedia},
  pages={11042--11051},
  year={2025}
}

@article{sun2025spiking,
  title={Spiking world model with multicompartment neurons for model-based reinforcement learning},
  author={Sun, Yinqian and Zhao, Feifei and Lyu, Mingyang and Zeng, Yi},
  journal={Proceedings of the National Academy of Sciences},
  volume={122},
  number={50},
  pages={e2513319122},
  year={2025},
  publisher={National Academy of Sciences}
}

@inproceedings{he2025msamba,
author = {He, Xilin and Liang, Haijian and Peng, Boyi and Xie, Weicheng and Khan, Muhammad Haris and Song, Siyang and Yu, Zitong},
title = {MSAmba: exploring multimodal sentiment analysis with state space models},
year = {2025},
isbn = {978-1-57735-897-8},
publisher = {AAAI Press},
url = {https://doi.org/10.1609/aaai.v39i2.32120},
doi = {10.1609/aaai.v39i2.32120},
booktitle = {Proceedings of the Thirty-Ninth AAAI Conference on Artificial Intelligence and Thirty-Seventh Conference on Innovative Applications of Artificial Intelligence and Fifteenth Symposium on Educational Advances in Artificial Intelligence},
articleno = {147},
series = {AAAI'25/IAAI'25/EAAI'25}
}

@inproceedings{liu2018efficient,
  title={Efficient low-rank multimodal fusion with modality-specific factors},
  author={Liu, Zhun and Shen, Ying and Lakshminarasimhan, Varun Bharadhwaj and Liang, Paul Pu and Zadeh, AmirAli Bagher and Morency, Louis-Philippe},
  booktitle={Proceedings of the 56th Annual Meeting of the Association for Computational Linguistics (Volume 1: Long Papers)},
  pages={2247--2256},
  year={2018}
}

@inproceedings{tsai2019multimodal,
  title={Multimodal transformer for unaligned multimodal language sequences},
  author={Tsai, Yao-Hung Hubert and Bai, Shaojie and Liang, Paul Pu and Kolter, J Zico and Morency, Louis-Philippe and Salakhutdinov, Ruslan},
  booktitle={Proceedings of the 57th annual meeting of the association for computational linguistics},
  pages={6558--6569},
  year={2019}
}

@inproceedings{han2021improving,
  title={Improving multimodal fusion with hierarchical mutual information maximization for multimodal sentiment analysis},
  author={Han, Wei and Chen, Hui and Poria, Soujanya},
  booktitle={Proceedings of the 2021 conference on empirical methods in natural language processing},
  pages={9180--9192},
  year={2021}
}

@inproceedings{hu2022unimse,
  title={UniMSE: Towards unified multimodal sentiment analysis and emotion recognition},
  author={Hu, Guimin and Lin, Ting-En and Zhao, Yi and Lu, Guangming and Wu, Yuchuan and Li, Yongbin},
  booktitle={Proceedings of the 2022 conference on empirical methods in natural language processing},
  pages={7837--7851},
  year={2022}
}

@inproceedings{zadeh2018multimodal,
  title={Multimodal language analysis in the wild: Cmu-mosei dataset and interpretable dynamic fusion graph},
  author={Zadeh, AmirAli Bagher and Liang, Paul Pu and Poria, Soujanya and Cambria, Erik and Morency, Louis-Philippe},
  booktitle={Proceedings of the 56th Annual Meeting of the Association for Computational Linguistics (Volume 1: Long Papers)},
  pages={2236--2246},
  year={2018}
}

@inproceedings{yu2020ch,
  title={Ch-sims: A chinese multimodal sentiment analysis dataset with fine-grained annotation of modality},
  author={Yu, Wenmeng and Xu, Hua and Meng, Fanyang and Zhu, Yilin and Ma, Yixiao and Wu, Jiele and Zou, Jiyun and Yang, Kaicheng},
  booktitle={Proceedings of the 58th annual meeting of the association for computational linguistics},
  pages={3718--3727},
  year={2020}
}

@article{larkum2013cellular,
  title={A cellular mechanism for cortical associations: an organizing principle for the cerebral cortex},
  author={Larkum, Matthew},
  journal={Trends in neurosciences},
  volume={36},
  number={3},
  pages={141--151},
  year={2013},
  publisher={Elsevier}
}

@article{major2013active,
  title={Active properties of neocortical pyramidal neuron dendrites},
  author={Major, Guy and Larkum, Matthew E and Schiller, Jackie},
  journal={Annual review of neuroscience},
  volume={36},
  number={1},
  pages={1--24},
  year={2013},
  publisher={Annual Reviews}
}

@article{poirazi2020illuminating,
  title={Illuminating dendritic function with computational models},
  author={Poirazi, Panayiota and Papoutsi, Athanasia},
  journal={Nature reviews neuroscience},
  volume={21},
  number={6},
  pages={303--321},
  year={2020},
  publisher={Nature Publishing Group UK London}
}

@ARTICLE{yao2025scaling,
  author={Yao, Man and Qiu, Xuerui and Hu, Tianxiang and Hu, Jiakui and Chou, Yuhong and Tian, Keyu and Liao, Jianxing and Leng, Luziwei and Xu, Bo and Li, Guoqi},
  journal={IEEE Trans. Pattern Anal. Mach. Intell.}, 
  title={Scaling spike-driven transformer with efficient spike firing approximation training}, 
  year={2025},
  volume={47},
  number={4},
  pages={2973-2990},
  doi={10.1109/TPAMI.2025.3530246}
}

@ARTICLE{wu2018stbp,
    
AUTHOR={Wu, Yujie  and Deng, Lei  and Li, Guoqi  and Zhu, Jun  and Shi, Luping },
           
TITLE={Spatio-Temporal Backpropagation for Training High-Performance Spiking Neural Networks},
          
JOURNAL={Frontiers in Neuroscience},
          
VOLUME={Volume 12 - 2018},
  
YEAR={2018},
  
URL={https://www.frontiersin.org/journals/neuroscience/articles/10.3389/fnins.2018.00331},
  
DOI={10.3389/fnins.2018.00331},
  
ISSN={1662-453X}}

@inproceedings{fang2021sew,
 author = {Fang, Wei and Yu, Zhaofei and Chen, Yanqi and Huang, Tiejun and Masquelier, Timoth\'{e}e and Tian, Yonghong},
 booktitle = {Advances in Neural Information Processing Systems},
 editor = {M. Ranzato and A. Beygelzimer and Y. Dauphin and P.S. Liang and J. Wortman Vaughan},
 pages = {21056--21069},
 publisher = {Curran Associates, Inc.},
 title = {Deep Residual Learning in Spiking Neural Networks},
 url = {https://proceedings.neurips.cc/paper_files/paper/2021/file/afe434653a898da20044041262b3ac74-Paper.pdf},
 volume = {34},
 year = {2021}
}

@inproceedings{
zhou2023spikformer,
title={Spikformer: When Spiking Neural Network Meets Transformer },
author={Zhaokun Zhou and Yuesheng Zhu and Chao He and Yaowei Wang and Shuicheng YAN and Yonghong Tian and Li Yuan},
booktitle={The Eleventh International Conference on Learning Representations },
year={2023},
url={https://openreview.net/forum?id=frE4fUwz_h}
}

@inproceedings{
yao2023spikedriven,
title={Spike-driven Transformer},
author={Man Yao and JiaKui Hu and Zhaokun Zhou and Li Yuan and Yonghong Tian and Bo XU and Guoqi Li},
booktitle={Thirty-seventh Conference on Neural Information Processing Systems},
year={2023},
url={https://openreview.net/forum?id=9FmolyOHi5},
  volume={36}
}

@inproceedings{spikeyolo,
author = {Luo, Xinhao and Yao, Man and Chou, Yuhong and Xu, Bo and Li, Guoqi},
title = {Integer-Valued Training and Spike-Driven Inference Spiking Neural Network for High-Performance and Energy-Efficient Object Detection},
year = {2024},
isbn = {978-3-031-73410-6},
publisher = {Springer-Verlag},
address = {Berlin, Heidelberg},
url = {https://doi.org/10.1007/978-3-031-73411-3_15},
doi = {10.1007/978-3-031-73411-3_15},
booktitle = {Computer Vision – ECCV 2024: 18th European Conference, Milan, Italy, September 29–October 4, 2024, Proceedings, Part XXXII},
pages = {253–272},
numpages = {20},
location = {Milan, Italy}
}

@inproceedings{yang-etal-2023-confede,
    title = "{C}on{FEDE}: Contrastive Feature Decomposition for Multimodal Sentiment Analysis",
    author = "Yang, Jiuding  and
      Yu, Yakun  and
      Niu, Di  and
      Guo, Weidong  and
      Xu, Yu",
    editor = "Rogers, Anna  and
      Boyd-Graber, Jordan  and
      Okazaki, Naoaki",
    booktitle = "Proceedings of the 61st Annual Meeting of the Association for Computational Linguistics (Volume 1: Long Papers)",
    month = jul,
    year = "2023",
    address = "Toronto, Canada",
    publisher = "Association for Computational Linguistics",
    url = "https://aclanthology.org/2023.acl-long.421/",
    doi = "10.18653/v1/2023.acl-long.421",
    pages = "7617--7630"
}

@inproceedings{Loshchilov2017DecoupledWD,
  title={Decoupled Weight Decay Regularization},
  author={Ilya Loshchilov and Frank Hutter},
  booktitle={International Conference on Learning Representations},
  year={2017},
  url={https://api.semanticscholar.org/CorpusID:53592270}
}

@inproceedings{wang2025dlf,
  title     = {{DLF}: Disentangled-Language-Focused Multimodal Sentiment Analysis},
  author    = {Wang, Pan and Zhou, Qiang and Wu, Yawen and Chen, Tianlong and Hu, Jintao},
  booktitle = {Proceedings of the AAAI Conference on Artificial Intelligence},
  volume    = {39},
  number    = {20},
  pages     = {21180--21188},
  year      = {2025}
}

@inproceedings{he2026ebmc,
  title     = {Enhance-then-Balance Modality Collaboration for Robust Multimodal Sentiment Analysis},
  author    = {He, Kai and Ding, Yuhang and Wang, Xin and Li, Fang and Teng, Chong and Ji, Donghong},
  booktitle = {Proceedings of the IEEE/CVF Conference on Computer Vision and Pattern Recognition (CVPR)},
  pages     = {30183--30193},
  year      = {2026}
}

@inproceedings{sun2026ssu,
  title     = {Structures Meet Semantics: Multimodal Fusion via Graph Contrastive Learning},
  author    = {Sun, Jiawei and He, Shuang and Ou, Zhaoyang and Song, Mingli},
  booktitle = {Proceedings of the AAAI Conference on Artificial Intelligence},
  volume    = {40},
  number    = {30},
  pages     = {25691--25699},
  year      = {2026}
}

@article{polsky2004computational,
  title     = {Computational subunits in thin dendrites of pyramidal cells},
  author    = {Polsky, Alon and Mel, Bartlett W and Schiller, Jackie},
  journal   = {Nature Neuroscience},
  volume    = {7},
  number    = {6},
  pages     = {621--627},
  year      = {2004}
}

\appendix

\section{Additional Experimental Settings}
\label{sec:app:settings}

\paragraph{Datasets and Evaluation Metrics.}
We evaluate SMCF on three standard Multimodal Sentiment Analysis benchmarks:
CMU-MOSI~\citep{zadeh2016mosi}, CMU-MOSEI~\citep{zadeh2018multimodal}, and
CH-SIMS~\citep{yu2020ch}, using their standard training, validation, and test
splits. These three benchmarks are the standard testbeds for MSA, and CH-SIMS
additionally exhibits pronounced cross-modal conflict, which directly probes the
modality-collapse behavior our method targets. For CMU-MOSI and CMU-MOSEI, we
report binary accuracy and F1 score under the Has0 and Non0 settings, together
with seven-class accuracy (Acc-7), Mean Absolute Error (MAE), and Pearson
correlation (Corr). For CH-SIMS, we additionally report three-class and
five-class accuracy (Acc-3 and Acc-5). Acc-7 together with MAE and Corr are our
primary metrics because fine-grained sentiment intensity is a regression-like
target for which coarse binary accuracy is insufficient. Higher values indicate
better performance for accuracy, F1, and correlation, whereas lower MAE is
preferred.

\paragraph{Comparison Methods.}
We compare SMCF with representative ANN-based methods covering tensor fusion,
cross-modal attention, representation disentanglement, contrastive learning,
and state-space modeling. Unless otherwise specified, baseline results are taken
from their original publications using the standard dataset splits and
evaluation protocols. Results marked with $^{*}$ are reproduced using publicly
available implementations under our experimental environment.

\paragraph{Implementation Details.}
We implement SMCF using PyTorch and SpikingJelly~\citep{fang2023spikingjelly}.
All experiments are conducted on a single NVIDIA RTX 4090 GPU. Following
ALMT~\citep{zhang2023learning}, we employ pretrained BERT representations for
the linguistic modality and the standard acoustic and visual features provided
with each benchmark. All modality representations are projected into a common
hidden dimension of $D=128$ before spiking encoding and fusion.

SMCF and all ablation variants are optimized using
AdamW~\citep{Loshchilov2017DecoupledWD}, with learning rates of
$1\times10^{-5}$ for BERT parameters and $5\times10^{-4}$ for the remaining
parameters. The batch size is set to 32, and gradient norms are clipped at 4.0.
Each model is trained for 200 epochs. We select the checkpoint with the lowest
validation MAE and perform a single final evaluation on the test set, avoiding
test set-based model selection. For controlled ablations, all variants retain
identical data splits, encoders, optimization settings, and training schedules,
while changing only the target design component.

\paragraph{Training Objective and Per-Dataset Hyperparameters.}
The overall training objective combines an uncertainty-weighted task loss with
two auxiliary terms,
\begin{equation}
\mathcal{L} = \mathcal{L}_{\text{task}}
            + \lambda_{\text{align}}\,\mathcal{L}_{\text{align}}
            + \lambda_{\text{bal}}\,\mathcal{L}_{\text{bal}},
\end{equation}
where $\mathcal{L}_{\text{task}}$ is the uncertainty-aware regression loss,
$\mathcal{L}_{\text{align}}$ is the cross-compartment contrastive alignment
loss, and $\mathcal{L}_{\text{bal}}$ is the compartment-balance loss. The spike hyperparameters (spike
steps $T=4$ and neuron threshold $=0.5$) are identical
across all three datasets. Only the loss coefficients ($\lambda_{\text{align}}$,
$\lambda_{\text{bal}}$) and the gradient-clip norm are set \emph{separately for
each dataset} on the validation set by lowest validation MAE, because the three
benchmarks differ in scale, modality reliability, and label distribution;
Table~\ref{tab:hparams} lists these per-dataset values. The contrastive
alignment loss uses a temperature of $\tau=0.07$, and the uncertainty-aware task
loss uses $\alpha=0.3$, on all three datasets. Positive pairs for the alignment
loss are formed from binary (positive/negative) sentiment buckets on CMU-MOSI
and CMU-MOSEI and from five intensity buckets on CH-SIMS, reflecting its
finer-grained labels.

\begin{table}[t]
\centering\small
\setlength{\tabcolsep}{8pt}
\begin{tabular}{lccc}
\toprule
Dataset & $\lambda_{\text{align}}$ & $\lambda_{\text{bal}}$ & Grad clip \\
\midrule
CMU-MOSI  & 0.06 & 0.10 & 4.0 \\
CMU-MOSEI & 0.10 & 0.05 & 4.0 \\
CH-SIMS   & 0.20 & 0.10 & 3.0 \\
\bottomrule
\end{tabular}
\caption{Per-dataset loss coefficients and gradient-clip norm, each selected on
the validation set by lowest validation MAE. These differ across datasets owing
to their different scale, modality reliability, and label distributions; the
spike hyperparameters ($T$, threshold) are shared and reported in the text.}
\label{tab:hparams}
\end{table}

\begin{table}[t]
\centering\small
\setlength{\tabcolsep}{2pt}
\begin{tabular}{lccc|ccc}
\toprule
 & \multicolumn{3}{c|}{CMU-MOSI} & \multicolumn{3}{c}{CMU-MOSEI} \\
Model & Corr$\uparrow$ & Acc-7$\uparrow$ & MAE$\downarrow$ & Corr$\uparrow$ & Acc-7$\uparrow$ & MAE$\downarrow$ \\
\midrule
\textbf{SMCF} & 0.7979 & 50.45 & 0.7004 &  0.776 & 54.64 & 0.528 \\
\midrule
\multicolumn{7}{c}{\emph{Temporal Alignment}} \\
w/o self-Attn & 0.7913 &  47.17 &  0.7003 & 0.759 & 53.01 & 0.5437 \\
\multicolumn{7}{c}{\emph{Temporal Importance $\alpha$}} \\
w/o $\alpha$     &  0.7889 &  48.51 &  0.7075 & 0.7625 & 53.24 & 0.5406 \\
Uniform $\alpha$ & 0.7849 &  48.07 &  0.7167 & 0.7617 & 52.86 & 0.5386 \\
w/o Rescaling    &  0.7956 & 47.62 &  0.7044 & 0.7641 & 52.94 & 0.5352 \\
\multicolumn{7}{c}{\emph{Fusion Mechanism}} \\
Summation     &  0.7894 &  48.21 &  0.7094 & 0.7568 & 53.19 & 0.5411 \\
Concatenation &  0.7866 & 48.21 &  0.7107 & 0.7606 & 51.96 & 0.539 \\
\multicolumn{7}{c}{\emph{Recurrent Signal}} \\
w/o Recurrence & 0.7939 &  48.51 &  0.7183 & 0.7597 & 52.63 & 0.5449 \\
Spike          &  0.7890 &  47.02 &  0.7225 & 0.7563 & 51.89 &0.5471 \\
Membrane       & 0.7892  &  48.81 &  0.7094 & 0.7584 & 52.75 & 0.5308 \\
\multicolumn{7}{c}{\emph{Loss Components}} \\
only $\mathcal{L}_{\text{task}}$ &  0.7935 &  48.96 &  0.7071 & 0.7672 & 53.39 & 0.5383 \\
w/o $\mathcal{L}_{\text{bal}}$   &  0.7879 &  48.81 &  0.7118 & 0.7693& 53.65 & 0.5351 \\
w/o $\mathcal{L}_{\text{align}}$ &  0.7872 &  48.21 & 0.7096 & 0.7648 & 51.99 & 0.5440 \\
\bottomrule
\end{tabular}
\caption{Component ablation on CMU-MOSI/CMU-MOSEI across five design axes. Each variant changes only the target
component.}
\label{tab:ablation_full}
\end{table}
\section{Component Ablation}
\label{sec:app:component}
Table~\ref{tab:ablation_full} reports the five design axes on CMU-MOSI and
CMU-MOSEI. Each variant changes only the target component while retaining
identical encoders, temporal alignment, and optimization, and is evaluated at the
checkpoint with the lowest validation MAE. Across all five axes, the full SMCF
model attains the best Acc-7 and Corr on both datasets.

\paragraph{Temporal Alignment.}
Replacing the shared-query temporal alignment mechanism with per-modality
self-attention followed by adaptive pooling reduces Acc-7 by $3.28$ points on
MOSI and $1.63$ points on MOSEI. On MOSEI, the proposed alignment also improves
Corr from $0.7590$ to $0.7760$ and reduces MAE from $0.5437$ to $0.5280$. These
results indicate that directly mapping heterogeneous modality sequences onto
shared temporal slots is more effective than independently encoding and pooling
each modality.

\paragraph{Temporal Importance.}
Removing temporal importance reduces Acc-7 by $1.94$ points on MOSI and $1.40$
points on MOSEI. Assigning uniform importance degrades performance further, by
$2.38$ points on MOSI and $1.78$ points on MOSEI---the largest MOSEI drop among
the three variants---and raises MOSEI MAE from $0.5280$ to $0.5386$. Removing the
$T$-rescaling yields the weakest MOSI result, decreasing Acc-7 by $2.83$ points.
These results demonstrate the importance of both adaptive temporal weighting and
magnitude-preserving rescaling.

\paragraph{Fusion Architecture.}
Replacing three-compartment fusion with summation decreases Acc-7 by $2.24$
points on MOSI and $1.45$ points on MOSEI. Concatenation performs no better,
dropping $2.24$ points on MOSI and $2.68$ points on MOSEI, and remains below SMCF
across all three reported metrics. These consistent gaps suggest that maintaining
compartment-specific pathways before neuronal integration benefits fine-grained
sentiment prediction.

\paragraph{Recurrent Signal.}
We compare recurrence using no recurrent signal, previous spikes, membrane
potential, and the GRU-based continuous recurrent state. Spike recurrence
performs below no recurrence on all three MOSI metrics and yields slightly lower
Acc-7 and higher MAE on MOSEI. Membrane recurrence improves over spike
recurrence, while the continuous recurrent state achieves the strongest results
on both datasets. Compared with membrane recurrence, it improves Acc-7 by $1.64$
points on MOSI and $1.89$ points on MOSEI, supporting the benefit of propagating
non-discretized contextual information across spike steps.

\paragraph{Training Objectives.}
The full training objective achieves the strongest overall results on both
datasets. On MOSI, using either auxiliary loss alone slightly underperforms the
task-only objective, whereas combining both improves Acc-7 by $1.49$ points. On
MOSEI, the full objective improves Acc-7 by $1.25$ points and reduces MAE by
$0.0103$ relative to task-only training. Removing either auxiliary loss degrades
performance, indicating that alignment and compartment-activity regularization
provide complementary supervision.

\section{Compartment--Modality Mapping}
\label{sec:app:mapping}
We exhaustively test all $3!=6$ permutations of the modality-to-compartment
assignment (Table~\ref{tab:abl_mapping}). All six configurations perform within
$1.79$ Acc-7 points of each other, indicating that the benefit of
multi-compartment fusion derives from the \emph{principle of structural
segregation} rather than any specific role-to-modality assignment. We adopt
T-A-V as default, motivated by the biological roles of apical (top-down
context), soma (integrative modulation), and basal (feedforward drive)
compartments.

\begin{table}[h]
\centering\small
\setlength{\tabcolsep}{8pt}
\begin{tabular}{lccc}
\toprule
Mapping (A-B-S) & Corr$\uparrow$ & Acc-7$\uparrow$ & MAE$\downarrow$ \\
\midrule
A-T-V          & 0.7909          & 48.66          & 0.7066 \\
A-V-T          & 0.7915          & 48.96          & 0.7067 \\
V-T-A          & 0.7826          & 48.66          & 0.7158 \\
V-A-T          & 0.7930          & 49.26          & 0.7049 \\
T-V-A          & 0.7939          & 49.55          & \textbf{0.6967} \\
\textbf{T-A-V (Ours)} & \textbf{0.7979} & \textbf{50.45} & 0.7004 \\
\bottomrule
\end{tabular}
\caption{All six modality-to-compartment permutations on CMU-MOSI. Acc-7 varies
by only $1.79$ points across configurations, confirming that the benefit stems
from segregation, not a specific assignment.}
\label{tab:abl_mapping}
\end{table}



\section{Module-Level Energy and Complexity Breakdown}
\label{sec:app:energy}
To clarify the exact operational boundaries of our hybrid spiking--dense architecture, Table~\ref{tab:energy_breakdown} itemizes the inference energy consumption of the SMCF prediction backend on CMU-MOSI ($D=128, T=4$) under 45-nm CMOS metrics ($4.6$~pJ/MAC, $3.7$~pJ/Mul, $0.9$~pJ/AC). Pretrained front-end feature extractors (such as BERT) are excluded as they are shared identically across baseline protocols. Pure compute energy for the fusion and encoding backend totals $0.39$~mJ ($2.45\times 10^6$~pJ inside the SMCF core equations plus spiking encoders), while accounting for trained weight loading brings total backend energy to $1.15$~mJ.

\begin{table}[h]
\centering\small
\setlength{\tabcolsep}{4pt}
\begin{tabular}{lccc}
\toprule
Backend Component & Computation Type & Energy w/ Weights (mJ) & Share (\%) \\
\midrule
Input Linear Projection & Dense & 0.030 & 2.6\% \\
SpikformerBlocks ($\times 3$) & Event-Driven Spiking & 0.259 & 22.5\% \\
TA-Align (Query Cross-Attn) & Dense & 0.857 & 74.5\% \\
SMCF Compartment Gating & Hybrid & 0.002 & 0.2\% \\
Continuous GRUCell & Dense & 0.002 & 0.2\% \\
Regression Head & Dense & $<0.001$ & $<0.1\%$ \\
\midrule
\textbf{Total Backend (w/ Weights)} & \textbf{Hybrid Spiking--Dense} & \textbf{1.150} & \textbf{100\%} \\
\textbf{Backend Compute-Only (Table~\ref{tab:efficiency})} & \textbf{MAC/AC Compute} & \textbf{0.390} & -- \\
\bottomrule
\end{tabular}
\caption{Module-level energy accounting on CMU-MOSI ($D=128, T=4$) excluding front-end feature extractors.}
\label{tab:energy_breakdown}
\end{table}

\section{Additional Gradient Dynamics}
\label{sec:app:gradstab}
We provide additional CMU-MOSEI gradient dynamics under different random seeds
to examine the stability of the compartment-wise optimization patterns.

\begin{figure}[t]
\centering
\includegraphics[width=\linewidth]{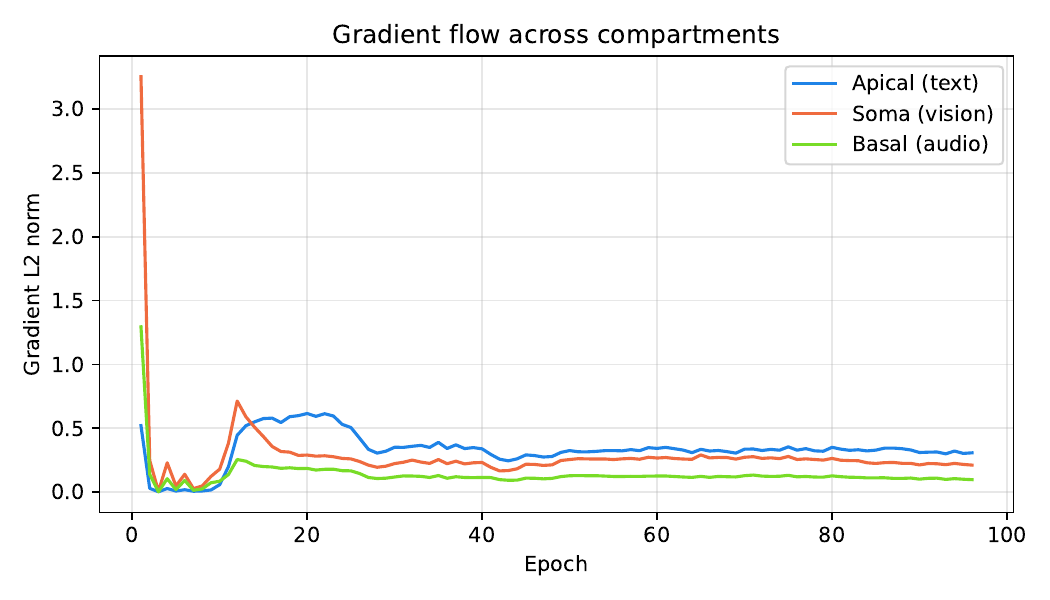}
\caption{Compartment-wise gradient dynamics on CMU-MOSEI with seed 0.}
\label{fig:gradflow_seed0}
\end{figure}

\begin{figure}[t]
\centering
\includegraphics[width=\linewidth]{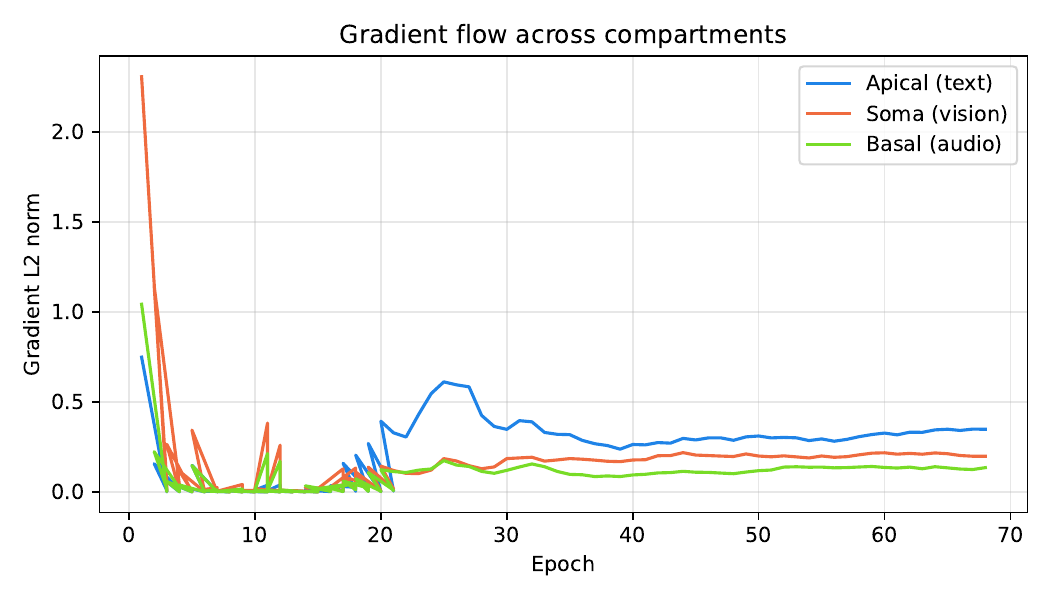}
\caption{Compartment-wise gradient dynamics on CMU-MOSEI with seed 1.}
\label{fig:gradflow_seed1}
\end{figure}

\end{document}